\documentclass{article}

\PassOptionsToPackage{numbers,compress}{natbib}
\usepackage[dblblindworkshop,final]{neurips_2026}

\workshoptitle{9th Workshop on Machine Learning and the Physical Sciences (ML4PS 2026)}

\makeatletter
\renewcommand{\@trackname}{\@workshoptitle}
\makeatother

\usepackage[utf8]{inputenc} 
\usepackage[T1]{fontenc}    

\usepackage{xcolor}
\usepackage{hyperref}

\definecolor{citecolor}{HTML}{A02070}
\definecolor{linkcolor}{HTML}{193B70}
\definecolor{urlcolor}{HTML}{193B70}

\hypersetup{
    colorlinks = true,
    citecolor  = citecolor,
    linkcolor  = linkcolor,
    urlcolor   = urlcolor
}

\usepackage{url}            
\usepackage{booktabs}       
\usepackage{amsfonts}       
\usepackage{nicefrac}       
\usepackage{microtype}      
\usepackage{xcolor}         
\usepackage{graphicx}
\usepackage{amsmath}
\usepackage{tabularx}
\usepackage{booktabs}

\usepackage{enumitem}
\usepackage{float}
\title{Forecasting Seismic Wavefields with Latent Flow Matching for Earthquake Early Warning}

\author{
    Yang Wang\textsuperscript{1},
    Dongwei Lyu\textsuperscript{1,2,3},
    Soon Hoe Lim\textsuperscript{5,6},
    Rie Nakata\textsuperscript{1,2,4},
    N. Benjamin Erichson\textsuperscript{1,2,*} \\[0.4em]
    \normalfont
    \textsuperscript{1}International Computer Science Institute
    \quad
    \textsuperscript{2}Lawrence Berkeley National Laboratory \\
    \textsuperscript{3}UC Berkeley
    \quad
    \textsuperscript{4}University of Tokyo
    \quad
    \textsuperscript{5}KTH Royal Institute of Technology \\
    \textsuperscript{6}Nordita, KTH and Stockholm University \\[0.3em]
    \textsuperscript{*}Correspondence: \url{erichson@lbl.gov}
}

\begin{document}
\raggedbottom

\clearpage

\maketitle

\begin{abstract}
Earthquake early warning requires accurate forecasts of ground shaking from seismic observations collected shortly after rupture onset. Forecasting large earthquakes is particularly challenging because the rupture may still be evolving and representative training data are scarce. We introduce GenWaveCastNet, a generative model based on latent flow matching that learns a conditional distribution of future seismic wavefields. To reduce computational cost, we learn a compact spatiotemporal representation of wavefield blocks using an autoencoder with a flow-matching decoder. A second flow-matching model generates successive blocks autoregressively in latent space, allowing us to sample long wavefield sequences. Trained only on small point-source earthquakes, GenWaveCastNet generates 100~s forecasts from 15.6~s of observations. Our model achieves lower wavefield prediction errors than the baselines on both held-out point-source earthquakes and larger finite-fault earthquakes spanning M4.5--M7.0. We also obtain more accurate estimates of peak ground velocity and its timing across most tested scenarios.
\end{abstract}

\section{Introduction}
\label{sec:introduction}

The goal of earthquake early warning is to predict the intensity
and timing of ground shaking before strong seismic waves reach
locations of interest. Conventional approaches estimate earthquake
source parameters, such as location and magnitude, from early
seismic observations and use empirical ground-motion models to
predict shaking~\citep{meier2015gutenberg,trugman2019peak}.
This is particularly challenging for large earthquakes, where
the rupture may still be evolving and its final extent is
unknown at the time the first warning needs to be issued.
An alternative is to forecast the evolution of the seismic
wavefield directly from early observations, without explicitly
estimating the earthquake source parameters.

Physics-based approaches to wavefield forecasting combine
numerical wave propagation with data assimilation~\citep{hoshiba2015numerical,furumura2019early}, but repeated
simulations can be costly given the short time available for
early warning. Learning-based methods offer an alternative
and have been developed to predict ground-motion intensity~\citep{jozinovic2020rapid,munchmeyer2021team,datta2022deepshake,clements2024grapes},
individual waveforms~\citep{furumura2023early}, and full
seismic wavefields~\citep{yermakov2026seismic}.
Since large earthquakes are rare, a central question is how
well these models generalize beyond the small earthquakes
used for training. WaveCastNet~\citep{lyu2025rapid} showed that
a model trained exclusively on small point-source earthquakes
can forecast wavefields generated by larger finite-fault
earthquakes, though its accuracy decreases with magnitude.
Part of the difficulty is that early observations of a large
earthquake reveal only a fraction of the evolving rupture.
Several future wavefields may thus be consistent with the
same early observations. We investigate whether learning a
distribution of possible future wavefields, rather than
predicting a single deterministic outcome, can improve
forecasting.

\begin{figure}[!t]
    \centering
    \includegraphics[width=0.95\linewidth]{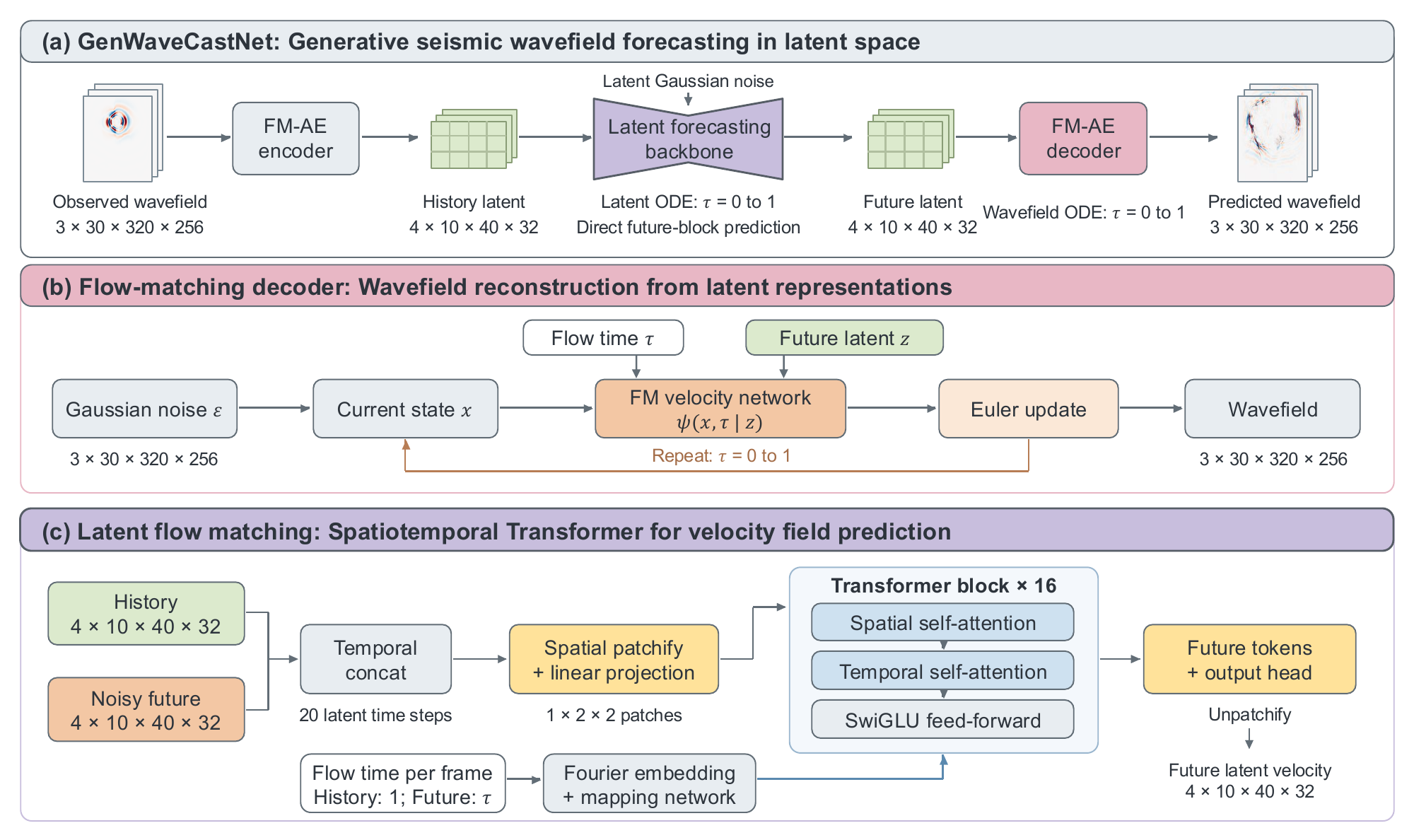}
    \vspace{-0.2cm}
    \caption{
    Overview of GenWaveCastNet. (a) Future wavefield blocks are
    generated by integrating a conditional flow in latent space,
    with longer forecasts obtained through autoregressive latent
    prediction. (b) The flow-matching decoder reconstructs
    wavefields at their original resolution by transforming
    Gaussian noise conditioned on the predicted latent block.
    (c) The latent flow-matching velocity field is parameterized
    by a spatiotemporal Transformer with 16 blocks that jointly
    process the history and noisy future latent representations
    using factorized spatial and temporal self-attention.
    }
    \label{fig:workflow}
\end{figure}

In this work, we introduce \emph{GenWaveCastNet}, which uses
flow matching~\citep{lipman2022flow} to learn the conditional
distribution of future seismic wavefields. Flow matching learns
a continuous transformation from Gaussian noise to samples from
a target distribution and has recently been used for forecasting
spatiotemporal physical systems~\citep{lim2025elucidating}.
However, applying flow matching directly to high-resolution
seismic wavefields is computationally expensive, as generating
each sample requires repeated evaluations of a neural network.
Following the idea of latent generative models
~\citep{rombach2022high,he2022latent}, we instead perform
forecasting in a lower-dimensional space. Our architecture
(Figure~\ref{fig:workflow}) builds on recent work on latent flow
matching for precipitation nowcasting
~\citep{schusterbauer2026probabilistic}. We first train a
spatiotemporal autoencoder that compresses wavefield blocks
in space and time and reconstructs them using a flow-matching
decoder. We then train a second flow-matching model to predict
the next latent block conditioned on the preceding block,
thereby forecasting several consecutive wavefield frames
jointly. To forecast longer sequences, we autoregressively
use each predicted latent block to condition the generation
of the next. The entire forecasting process thus takes place
in latent space, without having to decode and re-encode the
wavefields between prediction steps. The decoder is only needed
to recover the predicted wavefields at their original resolution.
By sampling different realizations of Gaussian noise, we can
generate an ensemble of forecasts from the same initial
observations.

We evaluate GenWaveCastNet using the WaveCastNet dataset
~\citep{lyu2025rapid}, which contains simulated earthquakes
in the San Francisco Bay Area. We train only on 300
small point-source earthquakes below M4.5 and evaluate the
model on both held-out point-source and larger finite-fault
earthquakes. Given only 15.6~s of seismic observations, we
generate wavefield forecasts over 100~s. Compared with
WaveCastNet, the ensemble-mean forecast reduces the relative
wavefield prediction error by 35\% on held-out point-source
earthquakes and yields lower errors at all tested finite-fault
magnitudes from M4.5 to M7.0. We also obtain more accurate
estimates of horizontal peak ground velocity and its timing
across most finite-fault scenarios. The M7 earthquake remains
the most difficult to forecast, but prediction accuracy improves
substantially when forecasts are initialized later in the rupture.

Our main contributions are:
\begin{itemize}[leftmargin=*]
    \item We introduce GenWaveCastNet, a generative architecture
    for seismic wavefield forecasting that uses flow matching
    for both wavefield reconstruction and latent prediction.
    Instead of a conventional variational autoencoder, we use
    a spatiotemporal autoencoder with a generative flow-matching
    decoder. The model generates ensembles of long wavefield
    sequences through autoregressive next-block prediction
    in latent space, without intermediate decoding or encoding.

    \item We demonstrate that GenWaveCastNet, trained exclusively
    on small point-source earthquakes, improves forecasting
    accuracy over existing baselines on both held-out point-source earthquakes and larger finite-fault earthquakes spanning  M4.5--M7.0. Compared with WaveCastNet, we also obtain more
    accurate predictions of peak ground velocity and its timing
    across most tested scenarios.
\end{itemize}

\section{GenWaveCastNet: Latent Flow Matching for Wavefield Forecasting}
\label{sec:method}

Given an observed block of seismic wavefields
$\mathbf{x}_h=(\mathbf{X}_1,\ldots,\mathbf{X}_T)$,
we aim to learn the conditional distribution of the next block
$\mathbf{x}_f=(\mathbf{X}_{T+1},\ldots,\mathbf{X}_{2T})$,
where $\mathbf{X}_t\in\mathbb{R}^{3\times H\times W}$
contains the three components of surface particle velocity.
Predicting a block rather than an individual frame allows
us to model the spatial and temporal structure of the future
wavefield jointly. To avoid the computational cost of generative
modeling directly in wavefield space, GenWaveCastNet performs
these predictions in latent space (Fig.~\ref{fig:workflow}).
We learn this representation using a spatiotemporal
flow-matching autoencoder (FM-AE) adapted from
FREUD~\citep{schusterbauer2026probabilistic,gui2026adapting}.
The encoder $E_\phi$ progressively reduces the spatial
resolution using Transformer blocks with local and global
attention. To also exploit the temporal correlations of
seismic wavefields, we introduce a learned temporal merging
layer that combines spatial features from three consecutive
frames. A wavefield block of dimensions $3\times30\times320\times256$
is thus mapped to a latent block of dimensions
$4\times10\times40\times32$, reducing the number of scalar
values by a factor of 144. Since the compressed representation
may not uniquely determine fine-scale wavefield structures,
we use a generative decoder that learns the conditional
distribution $p_\psi(\mathbf{x}\mid\mathbf{z})$, where
$\mathbf{z}=E_\phi(\mathbf{x})$.
Reconstruction starts from Gaussian noise in wavefield space.
The decoder reduces the resolution of the noisy wavefield
to match that of the latent representation, concatenates
their features, and uses spatial and temporal attention
before restoring the original resolution. We jointly train
the encoder and decoder using the flow-matching objective
described below, with $\mathbf{x}$ as the target and
$\mathbf{z}$ as the condition. Instead of imposing a Gaussian prior through KL regularization, we regularize the encoder output during training using a hyperbolic tangent activation and small additive Gaussian noise.

Once the FM-AE is trained, we freeze its parameters and encode
consecutive wavefield blocks separately to obtain the history
and future latent representations $\mathbf{z}_h$ and
$\mathbf{z}_f$, standardized channel-wise using training-set
statistics. We learn the conditional distribution
$p_\theta(\mathbf{z}_f\mid\mathbf{z}_h)$ using flow matching
~\citep{lipman2022flow}. During training, we sample
$\boldsymbol{\epsilon}\sim\mathcal{N}(\mathbf{0},\mathbf{I})$
and $\tau\sim\mathcal{U}(0,1)$ and construct a linear path
$\mathbf{z}_\tau=(1-\tau)\boldsymbol{\epsilon}+\tau\mathbf{z}_f$,
where $\tau$ denotes flow time rather than physical time.
We train a neural network $v_\theta$ to approximate the
velocity along these paths by minimizing
\begin{equation}
    \mathcal{L}_{\mathrm{FM}} =
    \mathbb{E}_{\mathbf{z}_h,\mathbf{z}_f,
                \boldsymbol{\epsilon},\tau}
    \left[
        \left\|
        v_\theta(\mathbf{z}_\tau,\tau\mid\mathbf{z}_h)
        -(\mathbf{z}_f-\boldsymbol{\epsilon})
        \right\|_2^2
    \right].
    \label{eq:fm_loss}
\end{equation}
At inference, we encode the observed wavefield block once
and generate the next latent block by integrating
$\dot{\mathbf{z}}_\tau =
v_\theta(\mathbf{z}_\tau,\tau\mid\mathbf{z}_h)$
from Gaussian noise at $\tau=0$ to $\tau=1$.
To forecast longer sequences, we use each predicted latent
block to condition the next prediction, without decoding
and re-encoding intermediate wavefields. After reversing
the latent standardization, the FM-AE decoder reconstructs
each predicted wavefield block through a separate flow
integration in wavefield space. Both integrations use Euler's
method. By sampling independent realizations of Gaussian
noise, we generate ten forecast trajectories, each maintaining
its own latent history, and average their decoded wavefields
to obtain the ensemble-mean forecast.

\textbf{Spatiotemporal forecasting backbone.}
We parameterize the velocity field $v_\theta$ using a
spatiotemporal Transformer adapted from FREUD and
SiT~\citep{schusterbauer2026probabilistic,ma2024sit}.
Since the history and future blocks represent consecutive
segments of the wavefield, we concatenate $\mathbf{z}_h$
and $\mathbf{z}_\tau$ along the temporal dimension
(Fig.~\ref{fig:workflow}c). We partition each latent frame
into $2\times2$ spatial patches and project them into
512-dimensional tokens without further temporal compression.
The backbone consists of 16 Transformer blocks, each applying
spatial self-attention within individual frames followed by
temporal self-attention across frames at each spatial location.
This factorization allows the network to learn spatial and
temporal relationships at a lower computational cost than
joint space-time attention. To distinguish the clean history
from the noisy future, we assign a flow time of $1$ to the
history tokens and $\tau$ to the future tokens. The corresponding
flow-time embeddings modulate the normalization layers within
each Transformer block. Attention operates over both blocks,
but the network predicts the velocity only for the future
block, leaving the history fixed throughout flow integration.
Further architectural and training details are provided in
the Appendix.

\section{Results}
\label{sec:results}

We evaluate 100~s wavefield forecasts from 15.6~s of observations
using the relative Frobenius norm error (RFNE) and the normalized
inner product (ACC). GenWaveCastNet outperforms all baselines
on held-out point-source earthquakes (Table~\ref{tab:forecast_comparison}),
reducing RFNE by 35\% compared with WaveCastNet.

\begin{table*}[h]
\centering
\caption{Wavefield forecasting performance on held-out
point-source and finite-fault earthquakes.}
\label{tab:forecast_comparison}
\renewcommand{\arraystretch}{1.15}
\setlength{\tabcolsep}{5pt}
\resizebox{\textwidth}{!}{%
\begin{tabular}{l*{10}{c}}
\toprule
& \multicolumn{2}{c}{Point-source earthquakes}
& \multicolumn{8}{c}{Finite-fault earthquakes} \\
\cmidrule(lr){2-3}
\cmidrule(lr){4-11}
Magnitude
& \multicolumn{2}{c}{$<4.5$}
& \multicolumn{2}{c}{5}
& \multicolumn{2}{c}{6}
& \multicolumn{2}{c}{6.5}
& \multicolumn{2}{c}{7} \\
\cmidrule(lr){2-3}
\cmidrule(lr){4-5}
\cmidrule(lr){6-7}
\cmidrule(lr){8-9}
\cmidrule(lr){10-11}
Model
& RFNE$\downarrow$ & ACC$\uparrow$
& RFNE$\downarrow$ & ACC$\uparrow$
& RFNE$\downarrow$ & ACC$\uparrow$
& RFNE$\downarrow$ & ACC$\uparrow$
& RFNE$\downarrow$ & ACC$\uparrow$ \\
\midrule
Seq2Seq (ConvLSTM)~\citep{shi2015convolutional}
& 0.32 & 0.95
& 0.44 & 0.91
& 0.61 & 0.82
& 0.87 & 0.55
& 0.92 & 0.39 \\
TimeSformer~\citep{bertasius2021space}
& 0.31 & 0.95
& 0.67 & 0.75
& 0.93 & 0.42
& 0.96 & 0.30
& 1.02 & 0.01 \\
Video Swin Transformer~\citep{liu2022video}
& 0.31 & 0.95
& 0.79 & 0.62
& 0.95 & 0.31
& 0.97 & 0.25
& 1.00 & 0.02 \\
WaveCastNet~\citep{lyu2025rapid}
& 0.20 & 0.98
& 0.39 & \textbf{0.92}
& 0.50 & 0.89
& 0.66 & 0.87
& 0.85 & 0.58 \\

VAE + latent flow matching
& 0.17 & 0.98
& 0.44 & 0.90
& 0.54 & 0.84
& 0.52 & 0.85
& 0.85 & 0.56 \\
GenWaveCastNet (ours)
& \textbf{0.13} & \textbf{0.99}
& \textbf{0.38} & \textbf{0.92}
& \textbf{0.47} & \textbf{0.90}
& \textbf{0.45} & \textbf{0.91}
& \textbf{0.78} & \textbf{0.66} \\
\bottomrule
\end{tabular}%
}
\end{table*}

\begin{figure}[!b]
    \centering
    \includegraphics[width=\linewidth]{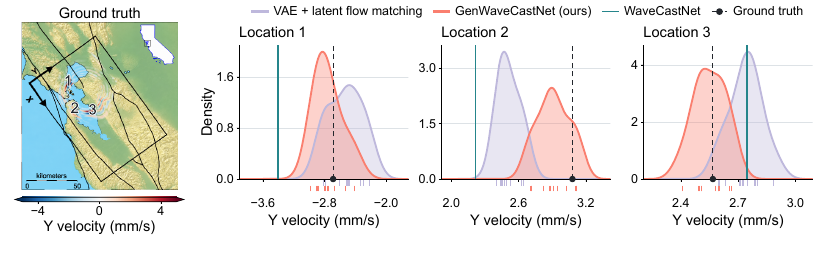}
    \vspace{-0.6cm}
    \caption{
    Predictive distributions of the $y$-component of particle
    velocity at three locations marked on the reference wavefield
    (left). Distributions for GenWaveCastNet and its VAE-based
    variant are estimated using Gaussian kernel density estimation
    from ten independent forecasts. Solid and dashed vertical lines
    indicate WaveCastNet predictions and reference values, respectively.
    }
    \label{fig:predictive_distributions}
\end{figure}

To assess the choice of autoencoder, we also consider a
variant that uses a VAE instead of the FM-AE while retaining
the latent forecasting backbone. The FM-AE yields lower
forecasting errors at every magnitude shown in
Table~\ref{tab:forecast_comparison}. A comparison of
reconstruction quality is provided in
Table~\ref{tab:reconstruction} and Fig.~\ref{fig:vae_reconstruction}.
Beyond point forecasts, GenWaveCastNet allows us to examine
the variability of predicted ground motion across ensemble
members. Figure~\ref{fig:predictive_distributions} illustrates
this at three spatial locations, where the estimated
predictive distributions encompass the reference values.

\begin{figure}[!t]
    \centering
    \includegraphics[width=0.95\linewidth]{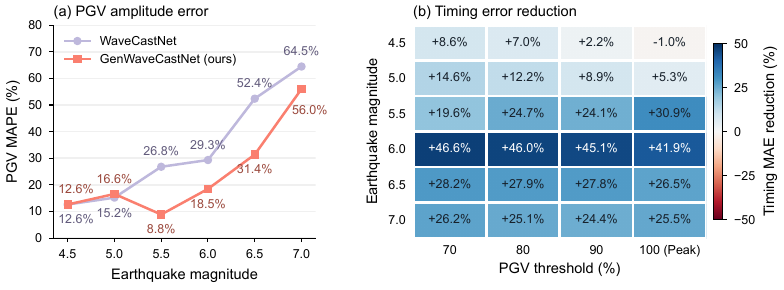}
    \vspace{-0.3cm}
    \caption{
    Accuracy of ground-motion amplitude and timing forecasts
    for finite-fault earthquakes. Panel (a) compares the mean
    absolute percentage error in horizontal PGV, while panel (b)
    shows the percentage reduction in timing error relative to
    WaveCastNet. Timing is evaluated at the first crossing of
    a given fraction of each waveform's own PGV, with 100\%
    corresponding to peak timing.
    }
    \label{fig:pgv_errors}
\end{figure}

Despite training exclusively on small point-source earthquakes,
GenWaveCastNet reduces RFNE compared with WaveCastNet at all
six finite-fault magnitudes, with the largest absolute
improvement at M6.5 (Table~\ref{tab:finite_fault_performance}).
For earthquake early warning, it is particularly important
to predict both the amplitude of strong ground motion and
when it occurs. We therefore evaluate horizontal peak ground
velocity (PGV) and the timing of ground motion relative to
its peak. As shown in Fig.~\ref{fig:pgv_errors}, GenWaveCastNet
reduces PGV amplitude errors at four of the six magnitudes
and threshold-crossing timing errors across all tested
magnitudes and thresholds, except for peak timing at M4.5.

\begin{figure}[!t]
    \centering
    \includegraphics[width=0.85\linewidth]{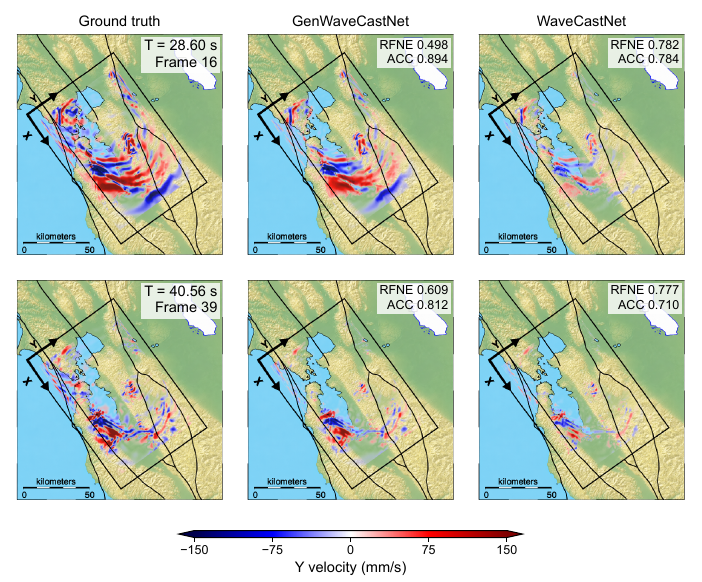}
    \setlength{\abovecaptionskip}{3pt}
    \caption{
    Comparison of reference wavefields and forecasts from
    GenWaveCastNet and WaveCastNet for the M7 earthquake.
    Forecasts are initialized at 20.8~s, with snapshots
    shown at 28.60~s and 40.56~s.
    }
    \label{fig:m7_wavefield_comparison}
\end{figure}

Forecasting the M7 earthquake remains difficult because
the rupture continues beyond the initial observation window.
We therefore investigate how forecasting accuracy changes
as more of the rupture is observed. When the forecast is
initialized at 20.8~s, GenWaveCastNet achieves an ACC of
0.85 and outperforms WaveCastNet at all tested forecast
start times (Fig.~\ref{fig:m7_observation_windows}).
The wavefield snapshots in Fig.~\ref{fig:m7_wavefield_comparison}
illustrate the forecasts obtained from this later
observation window.

\section{Conclusion}

With GenWaveCastNet, we extend seismic wavefield forecasting
from deterministic to generative modeling. Our experiments
show that latent flow matching improves forecasting accuracy
over existing baselines, even when forecasting large finite-fault
earthquakes not encountered during training. The comparison
with a variational autoencoder also shows that the choice of
autoencoder matters for forecasting in latent space. Beyond
improving point forecasts, GenWaveCastNet allows us to sample
multiple future wavefields from the same early observations.

Our study is limited to simulated earthquakes in a single
geographical region. The difficulty of forecasting the M7
earthquake and the improvements obtained from later observation
windows illustrate the importance of observing the evolving
rupture. An interesting direction for future work is to evaluate
GenWaveCastNet on real seismic observations and investigate
how ensembles of wavefield forecasts can be used to estimate
the probability of exceeding critical ground-motion thresholds.

\begin{ack}
We acknowledge NSF, under Grant No. 2319621, the U.S. Department of Energy, Office of Science, Office of Advanced Scientific Computing Research, through the the RAPIDS Institute under the Scientific Discovery through Advanced Computing (SciDAC) program, under Contract No. DE-AC02-05CH11231 at Lawrence Berkeley National Laboratory. 
This work was also supported in part by the U.S. Geological
Survey (USGS) through the National Earthquake Hazards
Reduction Program (NEHRP).
The views, opinions, and/or findings expressed are those of the authors and should not be interpreted as representing the official views or policies of the U.S. Government.
\end{ack}

\bibliographystyle{plainnat}
\bibliography{References}


\clearpage

\appendix

\section{Related Work}

\section{Additional Related Work}
\label{app:related_work}

\textbf{Learning-based seismic wavefield modeling.}
Recent advances in machine learning have opened new avenues
for modeling seismic wave propagation, with applications
ranging from seismic hazard assessment to earthquake early
warning. A recent review by~\citet{li2026machine} provides
an overview of learning-based approaches to ground-motion
prediction and identifies generalization, physical consistency,
and uncertainty quantification as important open challenges.
Generative models have been developed as alternatives to
numerical simulations, learning to synthesize seismic
waveforms conditioned on earthquake source parameters and
source--receiver geometries
~\citep{nakata2025simulating,ren2026learning}.
More recently, GMFlow~\citep{shi2026gmflow} uses latent
operator flow matching to generate spatially coherent
ground motions over large geographical domains.
While these approaches address the synthesis of ground
motions for specified earthquake scenarios, earthquake early
warning requires forecasting future ground motion before the
source characteristics are fully known.
WaveCastNet~\citep{lyu2025rapid} addresses this problem by
learning to predict the evolution of seismic wavefields
directly from early observations.
Along similar lines, SeismoGPT~\citep{esmail2026data}
uses an autoregressive Transformer to forecast
three-component seismograms at individual stations.
Our work instead focuses on learning a conditional
distribution over the joint spatial and temporal evolution
of regional seismic wavefields, with particular emphasis
on generalization from small to large earthquakes.

\textbf{Generative spatiotemporal forecasting.}
Diffusion models have demonstrated considerable success
in modeling complex spatiotemporal distributions, particularly
in video generation
~\citep{ho2022video,harvey2022flexible,he2022latent,blattmann2023align}.
These developments have motivated their application to
physical systems~\citep{erichson2025flex}, where the goal
is not only to generate realistic samples but also to
accurately predict the evolution of the underlying dynamics.
Precipitation nowcasting is particularly closely related
to our problem, as it requires predicting future spatial
fields from a limited history of observations.
Diffusion-based approaches have shown promising results
for both forecasting accuracy and uncertainty estimation
in this setting~\citep{leinonen2023latent,nai2024reliable}.
Recent work has also investigated how the choice of
probability paths in flow matching affects the forecasting
of physical systems~\citep{lim2025elucidating}.
For time-critical applications such as earthquake early
warning, reducing the computational cost of generative
forecasting is particularly important. Recent work on
training-free samplers improves sample quality with few
network evaluations by adapting the integration time
steps to the learned velocity field~\citep{gupta2026sharpen}
or by analytically integrating an affine component of
the flow~\citep{lin2026arex}. A complementary approach
is variational streaming flow~\citep{hsu2026variational},
which generates probabilistic forecasts directly in
physical time rather than repeatedly integrating over
an auxiliary flow time.
Our architecture builds on FREUD
~\citep{schusterbauer2026probabilistic}, which combines
a frame-wise encoder with a generative flow-matching
decoder for precipitation nowcasting.
We extend this approach to compress wavefield sequences
jointly in space and time and investigate whether latent
flow matching improves forecasting accuracy under changes
in earthquake magnitude and rupture characteristics.

\textbf{Reconstruction and forecasting from sparse observations.}
An important challenge in modeling physical systems is that
their full spatial states are rarely accessible through
direct measurements. Learning-based methods have been
developed to reconstruct high-dimensional fields from
a small number of sensors~\citep{erichson2020shallow}
and to forecast their temporal evolution directly from
sparse measurements~\citep{song2024forecasting}.
This problem is particularly relevant in seismology,
where seismic stations are unevenly distributed and
large regions may lack instrumentation.
The recently introduced Seismic Wavefield Common Task
Framework~\citep{yermakov2026seismic} provides a common
basis for evaluating reconstruction, forecasting, and
generalization across seismic datasets under different
measurement and data availability constraints.
In the present study, we assume access to the initial
wavefield to isolate the problem of forecasting its future
evolution. An important direction for future work is to
combine wavefield reconstruction from sparse seismic
measurements with generative forecasting, accounting for
uncertainty arising from both incomplete observations
and the unknown evolution of the earthquake rupture.

\section{Data and Preprocessing}
\label{app:data_preprocessing}

We use the simulated earthquake dataset introduced in the
WaveCastNet study~\citep{lyu2025rapid}, which covers the San
Francisco Bay Area. The point-source earthquakes are divided
into training, validation, and test sets of 300, 45, and 30
events, respectively, all below M4.5. The finite-fault scenarios,
which span M4.5--M7.0, are used only for testing. Each wavefield
frame contains the three components of surface particle velocity.
We use a cropped spatial grid of $320\times256$ and retain every
second simulation frame within each wavefield block, giving a
temporal sampling interval of 0.52~s. Each 30-frame block
therefore represents 15.6~s of wavefield evolution. We extract
individual blocks for autoencoder training and pairs of
consecutive blocks for latent forecasting. Windows are drawn at
different times after rupture onset within
each event, and the data are split by earthquake rather than by
window. The finite-fault experiments therefore test transfer to
extended ruptures not represented in the training set. Further
details of the numerical simulations
are given in~\citet{lyu2025rapid}.

\section{Architecture and Training Details}
\label{app:architecture}
\label{app:Implementation Details}

\textbf{Flow-matching autoencoder.}
Our autoencoder builds on FREUD and hierarchical diffusion
Transformers~\citep{schusterbauer2026probabilistic,gui2026adapting,crowson2024scalable},
with additional layers for temporal compression and restoration.
The encoder first processes individual frames using $4\times4$
spatial patches and two Transformer blocks with 96-dimensional
tokens, three attention heads, and $7\times7$ neighborhood attention.
A $2\times2$ spatial token-merging layer is followed by four
Transformer blocks with 384-dimensional tokens, six attention
heads, and global spatial attention. We encode spatial positions
using two-dimensional axial rotary positional embeddings (RoPE).
A learned temporal merging layer combines features from every
three consecutive frames, followed by a projection to four
latent channels. The encoder thus maps wavefield blocks of
shape $3\times30\times320\times256$ to latent blocks of shape
$4\times10\times40\times32$. We apply a hyperbolic tangent
activation to the encoder output and add Gaussian noise with
a standard deviation of $10^{-3}$ during training. The activation
bounds the unperturbed latent values, while the noise exposes the
decoder to small perturbations of these values. The forecasting
implementation uses the frozen encoder without
this perturbation by default. We do not regularize
the latents to follow a Gaussian prior; the distribution of the
encoded wavefields is learned by the forecasting model instead.

The decoder progressively reduces the resolution of the noisy
wavefield and concatenates its features with the latent
representation at the bottleneck. The bottleneck consists of 12
Transformer blocks with 384-dimensional tokens, six attention
heads, and factorized spatial and temporal self-attention.
The downsampling and upsampling stages each contain two
local-attention blocks with $7\times7$ spatial and three-frame
temporal neighborhoods. Token splitting reverses the spatial and temporal merging
operations,
and skip connections carry features of the noisy wavefield from
the downsampling to the upsampling stages. These are internal
connections in the decoder, not connections to the original
wavefield supplied to the encoder. Flow-time embeddings condition
the network through adaptive root mean square normalization (RMSNorm).
The decoder outputs a flow velocity at the original wavefield resolution.

\textbf{Autoencoder training objective.}
For clarity, we write the reconstruction objective explicitly in
wavefield space. Let $\mathbf{x}$ be a training block,
$\boldsymbol{\epsilon}_x\sim\mathcal{N}(\mathbf{0},\mathbf{I})$
be noise of the same shape, and $\tau\sim\mathcal{U}(0,1)$.
The decoder is conditioned on the encoded block
$\mathbf{z}=E_\phi(\mathbf{x})$ (including the training perturbation)
and receives the interpolated wavefield
$\mathbf{x}_\tau=(1-\tau)\boldsymbol{\epsilon}_x+\tau\mathbf{x}$.
Using the noise-to-data convention of the main paper, the loss is
\begin{equation}
    \mathcal{L}_{\mathrm{AE}}(\phi,\psi)=
    \mathbb{E}_{\mathbf{x},\boldsymbol{\epsilon}_x,\tau}
    \left[\left\|
    v_\psi(\mathbf{x}_\tau,\tau\mid\mathbf{z})
    -(\mathbf{x}-\boldsymbol{\epsilon}_x)
    \right\|_2^2\right],
    \label{eq:appendix_ae_loss}
\end{equation}
where the expectation also includes the encoder perturbation.
In both training stages, the squared velocity error is averaged
over tensor elements. Gradients pass through the latent
representation to train the encoder jointly with the decoder.
For reconstruction, we hold $\mathbf{z}$ fixed and integrate
the decoder velocity from fresh Gaussian noise.

\textbf{Spatiotemporal forecasting backbone.}
The forecasting model is adapted from the latent-space model
in FREUD and SiT~\citep{schusterbauer2026probabilistic,ma2024sit}.
The history and noisy future blocks each contain ten latent
frames. We concatenate them along the temporal dimension and
partition each frame into $2\times2$ spatial patches, resulting
in a sequence of 20 frames with $20\times16$ tokens per frame,
or 6,400 tokens in total. Instead of computing attention over all
6,400 tokens jointly, we alternate spatial attention over the 320
tokens of each frame and temporal attention over the 20 frames at
each spatial token position. The two attention operations exchange
information across both dimensions while limiting the size of the
attention matrices. Each of the 16 Transformer blocks operates
on 512-dimensional
tokens and uses eight attention heads. Spatial self-attention
and temporal self-attention are followed by a SwiGLU feedforward
network with an expansion factor of three. Attention uses cosine
similarity, with two-dimensional axial RoPE for spatial positions
and one-dimensional RoPE for temporal positions. Flow time is
encoded using Fourier features and a three-block mapping network.
The resulting embeddings modulate scale-only adaptive RMSNorm
layers. We assign flow time $1$ to the history tokens and $\tau$
to the future tokens. Thus, the history is always supplied as a
clean latent block, whereas the future is supplied at its current
position along the probability path. The two blocks interact
through self-attention rather than a separate cross-attention
branch. The output head retains only the future
tokens and unpatchifies them to predict the flow velocity at
the original latent resolution.

\textbf{Training.}
We first train the FM-AE to reconstruct wavefield blocks and then
freeze its parameters to train the forecasting model on pairs of
consecutive blocks. Table~\ref{tab:genwavecastnet_training} summarizes
the training settings. Both stages use the Lion optimizer with
$\beta_1=0.9$, $\beta_2=0.98$, and no weight decay. Learning rates
remain constant during training. The training scripts maintain
exponential moving averages of the model weights and select
checkpoints based on the corresponding validation flow-matching
mean squared error. These losses are evaluated on held-out
validation earthquakes in the respective representation spaces:
wavefield space for the FM-AE and latent space for the forecasting
network. The training scripts additionally monitor reconstruction
quality and autoregressive validation forecasts. The forecasting
objective itself is a one-block objective; gradients are not
propagated through a long autoregressive trajectory. Encoding the
history and target blocks separately is important because temporal
compression must not mix information from the observed block with
information from the future block.

\begin{table}[htbp]
    \centering
    \caption{Optimization settings for the two training stages of
    GenWaveCastNet.}
    \label{tab:genwavecastnet_training}
    \small
    \renewcommand{\arraystretch}{1.1}
    \begin{tabular}{@{}lcc@{}}
        \toprule
        Parameter & FM-AE & Latent forecasting \\
        \midrule
        Learning rate & $10^{-4}$ & $10^{-5}$ \\
        Global batch size & 64 & 96 \\
        Training iterations (approx.) & 217,000 & 105,000 \\
        \bottomrule
    \end{tabular}
\end{table}

\textbf{Latent standardization and inference.}
Before forecasting, we standardize the latent channels using
means and standard deviations estimated from the training data.
Writing $\mathbf{u}=E_\phi(\mathbf{x})$ for the native encoder
output, the standardized latent channel $c$ is
\begin{equation}
    z_c=\frac{u_c-\mu_c}{\sigma_c},
    \qquad u_c=\sigma_c z_c+\mu_c,
    \label{eq:appendix_latent_standardization}
\end{equation}
where $\mu_c$ and $\sigma_c$ are latent-channel statistics,
not physical-space normalization parameters. The same statistics
are used for the history and target blocks throughout training
and forecasting. Standardization puts the latent channels on a
comparable scale before constructing the Gaussian-to-data paths.

At inference, we generate the next latent block by integrating
the learned conditional velocity field from Gaussian noise at
$\tau=0$ to the generated latent at $\tau=1$. For $K$ uniform
Euler steps, the updates are
\begin{equation}
    \mathbf{z}_{(k+1)/K}=\mathbf{z}_{k/K}
    +\frac{1}{K}v_\theta(\mathbf{z}_{k/K},k/K\mid\mathbf{z}_h),
    \qquad k=0,\ldots,K-1.
    \label{eq:appendix_euler}
\end{equation}
The final state is the predicted future latent. For subsequent blocks,
we replace the history with this state and initialize a new flow
from independent noise. We reverse the latent standardization
before decoding and reconstruct the corresponding wavefields through
a separate Euler integration in wavefield space with the predicted
latent held fixed. Decoded wavefields are not fed back into the
latent history. Each Euler
step requires one evaluation of its corresponding velocity network.
The effect of varying the number of function evaluations (NFE)
is examined in Section~\ref{app:domain_shift_results}. We sample
ten independent trajectories, each maintaining its own latent
history, and concatenate the decoded blocks within each
trajectory. The ensemble-mean forecast is
$\widehat{\mathbf{x}}_{\mathrm{ens}}=
\frac{1}{10}\sum_{m=1}^{10}\widehat{\mathbf{x}}^{(m)}$,
where $\widehat{\mathbf{x}}^{(m)}$ denotes the wavefield forecast
from ensemble member $m$. The ensemble mean is formed in
wavefield space and is not fed
back into the latent forecasting model.

\textbf{VAE-based baseline.}
To study the choice of autoencoder, we compare GenWaveCastNet
with a variant that performs conditional latent flow matching
using a variational autoencoder (VAE)~\citep{kingma2013auto}
in place of the FM-AE. This variant is denoted VAE + latent
flow matching in Table~\ref{tab:forecast_comparison}. Whereas
the VAE uses KL regularization and a direct reconstruction
network, the FM-AE learns a generative decoder conditioned on
the latent representation. In a VAE, the encoder defines an
approximate posterior over latents and the KL penalty encourages
this posterior to match a reference prior. By contrast, the
FM-AE does not require its encoder to parameterize a posterior
with this form. It learns a compressed representation through
the conditional flow-matching reconstruction objective
(Eq.~\eqref{eq:appendix_ae_loss}).

Both variants use a flow-matching predictor. Since replacing the
autoencoder changes both the encoded training targets and the
reconstruction procedure, this comparison concerns the autoencoder
as a whole rather than the decoder in isolation. We
compare their reconstruction quality in
Section~\ref{app:vae_reconstruction}.

\section{Autoencoder Reconstruction Quality}
\label{app:vae_reconstruction}

The quality of a latent wavefield forecast depends in part on
how much information the autoencoder retains. Reconstruction
provides a way to examine this separately from the forecasting
problem: the latent is computed from the reference block rather
than predicted from an earlier block. We compare the VAE and
FM-AE under this setting and examine the effect of the decoder
integration budget on reconstruction.
Table~\ref{tab:reconstruction} reports reconstruction errors
on held-out point-source earthquakes. With five or ten decoder
function evaluations, the FM-AE yields lower mean squared error
(MSE) and higher wavefield pattern agreement (ACC) than the VAE,
while the reported relative Frobenius norm error (RFNE) and root
mean squared error (RMSE) are similar. The results change little
when increasing the number of decoder evaluations from five
to ten. A single decoder evaluation gives higher RFNE and lower
ACC than five evaluations. Five steps therefore appear sufficient
for this reconstruction experiment.

\begin{table}[htbp]
    \centering
    \caption{Reconstruction performance on held-out point-source
    earthquakes. Decoder NFE denotes the number of velocity-network
    evaluations used to reconstruct a wavefield block with the FM-AE.}
    \label{tab:reconstruction}
    \small
    \renewcommand{\arraystretch}{1.1}
    \begin{tabular*}{\linewidth}{@{\extracolsep{\fill}}lccccc@{}}
        \toprule
        Model & Decoder NFE & MSE$\downarrow$ & RMSE$\downarrow$
        & RFNE$\downarrow$ & ACC$\uparrow$ \\
        \midrule
        VAE   & -- & 0.03 & 0.10 & 0.20 & 0.98 \\
        FM-AE & 1  & 0.03 & 0.11 & 0.23 & 0.98 \\
        FM-AE & 5  & 0.02 & 0.10 & 0.20 & 0.99 \\
        FM-AE & 10 & 0.02 & 0.10 & 0.20 & 0.99 \\
        \bottomrule
    \end{tabular*}
\end{table}

\begin{figure}[!t]
    \centering
    \includegraphics[width=\linewidth]{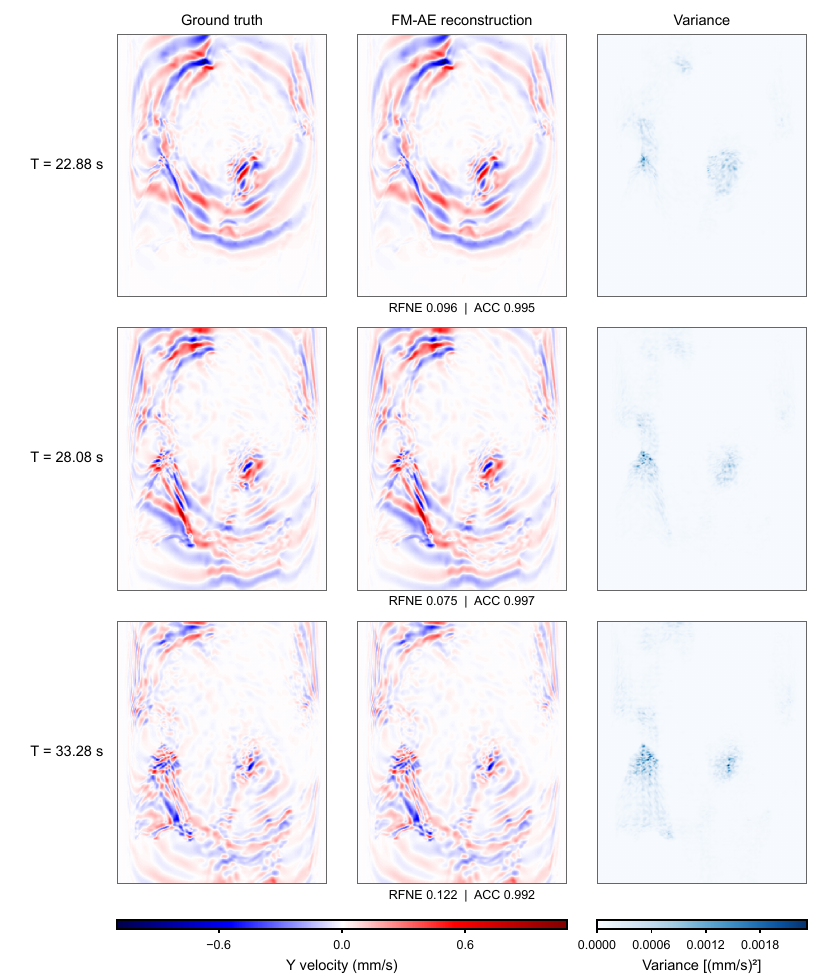}
    \caption{FM-AE reconstruction of the $y$-component of particle
    velocity for a point-source test earthquake at 22.88, 28.08,
    and 33.28~s. Columns show the reference wavefield, ensemble-mean
    reconstruction, and reconstruction variance. The same 30-frame
    block is encoded once and decoded ten times from independent
    Gaussian noise using five Euler steps.}
    \label{fig:fmae_reconstruction}
    \label{fig:vae_reconstruction}
\end{figure}

An important difference between the two autoencoders is that
the flow-matching decoder can generate multiple reconstructions
from the same latent representation.
Figure~\ref{fig:fmae_reconstruction} illustrates this for a
point-source test event. The ensemble-mean reconstruction
preserves the main wavefront structures, with ACC values ranging
from 0.992 to 0.997 for the three displayed snapshots. Differences
between individual reconstructions are spatially structured, with
higher sampling variance concentrated in regions of stronger and
more complex wave motion. This variability reflects the range of
reconstructions produced by the decoder from a fixed latent block.
Since the latent is encoded from the reference block, this example
isolates variation due to reconstruction rather than the uncertainty
introduced by predicting future latent blocks. In the forecasting
experiment, both stages contribute to the variation across the
ensemble members.

Reconstruction quality is only one aspect of the forecasting
problem. In
Table~\ref{tab:forecast_comparison}, GenWaveCastNet has lower RFNE
than the VAE-based variant at every magnitude reported in the main
paper, even though their reconstruction RFNE is comparable on the
point-source test set. At M6.5, the VAE-based variant already improves
on WaveCastNet in terms of RFNE, and replacing the VAE with the FM-AE
further reduces the error. These comparisons motivate evaluating
latent representations by their downstream forecasting performance
as well as their reconstruction quality.

\section{Additional Forecasting Results}
\label{app:domain_shift_results}

\textbf{Number of flow integration steps.}
GenWaveCastNet uses separate flow integrations for latent
prediction and wavefield reconstruction. To examine how many
Euler steps are needed for each, we compare five and ten
function evaluations in both stages of the forecasting procedure.
Each predictor evaluation operates in latent space, whereas each
decoder evaluation operates in wavefield space. As
shown in Table~\ref{tab:predictor_decoder_nfe}, increasing either
number has little effect on the reported point-forecast metrics,
with only a small reduction in the continuous ranked probability
score (CRPS). In this point-source experiment, the results do not
indicate a substantial benefit from doubling the number of steps
in either model.

\begin{table}[htbp]
    \centering
    \caption{Point-source forecasting performance for different
    numbers of predictor and decoder function evaluations. Each
    configuration uses ten forecast trajectories.}
    \label{tab:predictor_decoder_nfe}
    \small
    \renewcommand{\arraystretch}{1.1}
    \begin{tabular*}{\linewidth}{@{\extracolsep{\fill}}ccccccc@{}}
        \toprule
        Predictor NFE & Decoder NFE
        & RFNE$\downarrow$ & ACC$\uparrow$
        & MSE$\downarrow$ & RMSE$\downarrow$ & CRPS$\downarrow$ \\
        \midrule
        5  & 5  & 0.13 & 0.99 & 0.05 & 0.12 & 0.055 \\
        5  & 10 & 0.13 & 0.99 & 0.05 & 0.12 & 0.054 \\
        10 & 5  & 0.13 & 0.99 & 0.05 & 0.12 & 0.054 \\
        10 & 10 & 0.13 & 0.99 & 0.05 & 0.12 & 0.053 \\
        \bottomrule
    \end{tabular*}
\end{table}

\textbf{Generalization to finite-fault earthquakes.}
Table~\ref{tab:finite_fault_performance} extends the comparison
with WaveCastNet to all six finite-fault magnitudes and reports
CRPS for GenWaveCastNet. The generative model reduces RFNE at
every magnitude and matches or improves ACC. Both models have
their largest relative wavefield errors at M7. The gains are not
uniform across magnitudes: for example, GenWaveCastNet and WaveCastNet
have nearly identical RFNE at M5, whereas the error reduction at
M6.5 is considerably larger. Since CRPS is reported in physical
velocity units, its
magnitude should be interpreted in the context of the different
ground-motion amplitudes across events; it is not a relative error
like RFNE.

\begin{table}[htbp]
    \centering
    \caption{Wavefield forecasting performance across all six
    finite-fault magnitudes. CRPS is reported for GenWaveCastNet
    in mm/s.}
    \label{tab:finite_fault_performance}
    \small
    \renewcommand{\arraystretch}{1.1}
    \begin{tabular*}{\linewidth}{@{\extracolsep{\fill}}lccccc@{}}
        \toprule
        & \multicolumn{2}{c}{WaveCastNet}
        & \multicolumn{3}{c}{GenWaveCastNet} \\
        \cmidrule(lr){2-3}
        \cmidrule(lr){4-6}
        Magnitude & RFNE$\downarrow$ & ACC$\uparrow$
        & RFNE$\downarrow$ & ACC$\uparrow$ & CRPS$\downarrow$ \\
        \midrule
        4.5 & 0.37 & \textbf{0.93} & \textbf{0.32} & \textbf{0.93} & 0.005 \\
        5.0 & 0.39 & \textbf{0.92} & \textbf{0.38} & \textbf{0.92} & 0.028 \\
        5.5 & 0.46 & 0.92 & \textbf{0.32} & \textbf{0.95} & 0.150 \\
        6.0 & 0.50 & 0.89 & \textbf{0.47} & \textbf{0.90} & 0.480 \\
        6.5 & 0.66 & 0.87 & \textbf{0.45} & \textbf{0.91} & 3.400 \\
        7.0 & 0.85 & 0.58 & \textbf{0.78} & \textbf{0.66} & 9.100 \\
        \bottomrule
    \end{tabular*}
\end{table}

\begin{figure}[htbp]
    \centering
    \includegraphics[width=\linewidth]{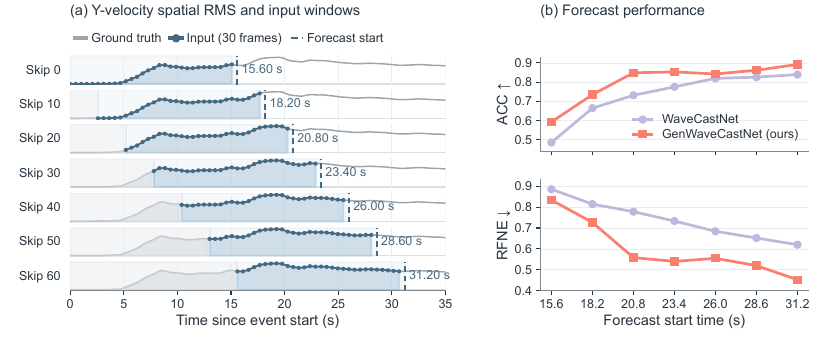}
    \caption{Effect of the observation window on M7 wavefield
    forecasting. The spatial RMS of the reference $y$-component
    of particle velocity in (a) indicates the evolution of the
    wavefield, with observation windows and forecast start times
    marked. Panel (b) compares RFNE and ACC for WaveCastNet and
    GenWaveCastNet at these start times.}
    \label{fig:m7_observation_windows}
\end{figure}

\textbf{Effect of the observation window.}
Since the M7 rupture continues beyond the initial 15.6~s
observation window, we examine whether forecasts improve when
initialized from later windows of the same length.
Figure~\ref{fig:m7_observation_windows} places the windows in
the context of the evolving wavefield and compares forecasting
accuracy at the corresponding start times. GenWaveCastNet has
lower RFNE and higher ACC than WaveCastNet at every tested
forecast start time. When initialized at 20.8~s, GenWaveCastNet
achieves an ACC of 0.85; the corresponding spatial forecasts
are shown in Fig.~\ref{fig:m7_wavefield_comparison} of the main
paper. Moving the observation window changes both the available
information about the evolving rupture and the forecast interval,
without changing the trained model or input block length.

\section{Evaluation Metrics}
\label{app:evaluation_metrics}

\textbf{Wavefield prediction error.}
Let $\mathbf{X}$ and $\widehat{\mathbf{X}}$ denote the reference
and predicted wavefields over the evaluation period. We quantify
prediction error and wavefield pattern agreement using the
relative Frobenius norm error (RFNE) and the normalized inner
product (ACC), respectively:
\begin{equation}
    \mathrm{RFNE} =
    \frac{\|\widehat{\mathbf{X}}-\mathbf{X}\|_F}{\|\mathbf{X}\|_F},
    \qquad
    \mathrm{ACC} =
    \frac{\langle\widehat{\mathbf{X}},\mathbf{X}\rangle_F}
    {\|\widehat{\mathbf{X}}\|_F\|\mathbf{X}\|_F}.
\end{equation}
The Frobenius norms and inner product include all three
velocity components, time frames, and spatial grid points,
without mean subtraction. Smaller RFNE indicates lower relative
prediction error, whereas ACC closer to one indicates better
agreement between the wavefield patterns. For GenWaveCastNet,
these metrics are computed using the ensemble-mean forecast.
The two metrics provide complementary information: a prediction
that differs from the reference by a positive scalar amplitude
factor has ACC equal to one, but will generally have nonzero RFNE.
We therefore report both metrics rather than treating pattern
agreement alone as a measure of forecasting accuracy. The tables
also report mean squared error (MSE) and root mean squared error
(RMSE), which quantify the magnitude of elementwise errors.

\textbf{Horizontal peak ground velocity.}
At grid point $(i,j)$ and time $t$, the horizontal particle speed
is $V_h(i,j,t)=\sqrt{v_x(i,j,t)^2+v_y(i,j,t)^2}$. The horizontal
peak ground velocity (PGV) over the forecast evaluation interval
$\mathcal{T}$ is $P(i,j)=\max_{t\in\mathcal{T}}V_h(i,j,t)$.
We report the mean absolute percentage error in horizontal PGV
over the spatial grid:
\begin{equation}
    E_{\mathrm{PGV}}=\frac{100}{HW}
    \sum_{i=1}^{H}\sum_{j=1}^{W}
    \frac{|\widehat{P}(i,j)-P(i,j)|}{P(i,j)},
\end{equation}
where $\widehat{P}$ denotes the predicted horizontal PGV. This
measures the spatial distribution of peak shaking amplitudes
irrespective of when the peak occurs.

\textbf{Threshold-crossing and peak timing errors.}
We measure the time at which the horizontal particle speed first
reaches a fraction $\alpha\in\{0.7,0.8,0.9,1.0\}$ of its peak
at each grid point:
\begin{equation}
    T_\alpha(i,j)=\min\left\{t\in\mathcal{T}:
    V_h(i,j,t)\geq\alpha P(i,j)\right\}.
\end{equation}
The predicted crossing time $\widehat{T}_\alpha(i,j)$ is defined
analogously using the predicted waveform's own PGV,
$\widehat{P}(i,j)$. For $\alpha=1$, the crossing time is the
first sampled time of maximum horizontal speed. Using each
waveform's own peak separates the timing of its strong motion
from its absolute amplitude error. The resulting quantity is a
relative-to-peak timing measure, not the time of crossing a common
absolute ground-motion threshold. Let $\Omega$
denote the grid points with valid crossing times for both the
reference and predicted waveforms. The mean absolute timing
error, in seconds, is
\begin{equation}
    E_{T,\alpha}=\frac{1}{|\Omega|}
    \sum_{(i,j)\in\Omega}
    \left|\widehat{T}_\alpha(i,j)-T_\alpha(i,j)\right|.
\end{equation}
The timing comparison in Fig.~\ref{fig:pgv_errors} reports the
percentage reduction in this error relative to WaveCastNet:
\begin{equation}
    R_\alpha=100\left(1-
    \frac{E_{T,\alpha}^{\mathrm{GenWaveCastNet}}}
         {E_{T,\alpha}^{\mathrm{WaveCastNet}}}\right).
\end{equation}
Positive values indicate an improvement over WaveCastNet.
For GenWaveCastNet, both PGV and threshold-crossing times are
computed from the ensemble-mean wavefield. Taking the peak of
this mean wavefield is generally different from averaging the
individual ensemble members' peaks; the former is the point-forecast
quantity used in our comparisons.

\textbf{Continuous ranked probability score (CRPS).}
Unlike the point-forecast metrics, the CRPS evaluates the
predictive distribution. For a scalar observation $y$ and
predictive cumulative distribution function $F$, it is defined
as
\begin{equation}
    \mathrm{CRPS}(F,y)=\int_{-\infty}^{\infty}
    \left(F(u)-\mathbf{1}\{u\geq y\}\right)^2\,\mathrm{d}u.
\end{equation}
Lower values indicate better probabilistic forecasts. Unlike
RFNE and ACC of the ensemble mean, CRPS can distinguish ensembles
with the same mean but different distributions. The CRPS has the
same physical units as the predicted quantity.

\end{document}